\documentclass[10pt,twocolumn,letterpaper]{article}
\ifdefined\pdfminorversion
\fi
\usepackage[T1]{fontenc}
\usepackage[pagenumbers]{cvpr}

\definecolor{cvprblue}{rgb}{0.21,0.49,0.74}
\usepackage[pagebackref,breaklinks,colorlinks,allcolors=cvprblue]{hyperref}
\usepackage{longtable}
\usepackage{marvosym}
\def\confName{CVPR}
\def\confYear{2027}
\newcommand{\method}{AnchorWorld\xspace}
\newcommand{\R}{\mathbb R}
\newcommand{\ind}{\mathbf 1}
\DeclareMathOperator*{\argmin}{arg\,min}
\title{AnchorWorld: Spatially Controllable 3D World Generation\\via Optimal Transport}
\author{%
Yinghao~Li\textsuperscript{1,*}\hspace{0.65em}%
Lingdong~Shen\textsuperscript{1,*}\hspace{0.65em}%
Jiacheng~Li\textsuperscript{2,*}\hspace{0.65em}%
Siheng~Wang\textsuperscript{3}\hspace{0.65em}%
Jiulu~Liu\textsuperscript{1}\hspace{0.65em}%
Zhengdao~Li\textsuperscript{4,\scriptsize\Letter}\\[0.4em]
{\normalsize\textsuperscript{1}\,Peking University\hspace{1em}%
\textsuperscript{2}\,Tsinghua University\hspace{1em}%
\textsuperscript{3}\,Westlake University\hspace{1em}%
\textsuperscript{4}\,Independent Researcher}\\[0.55em]
\href{https://hhhyl567.github.io/AnchorWorld-website/}{Project page}%
}

\makeatletter
\g@addto@macro\@thanks{%
  \footnotetext[1]{Equal contribution.}%
  \footnotetext[2]{Corresponding author: \href{mailto:lizhengdao@stu.pku.edu.cn}{lizhengdao@stu.pku.edu.cn}.}%
}
\g@addto@macro\@maketitle{%
\par\vspace{-16pt}
\begin{minipage}{\textwidth}
\centering
\includegraphics[width=\textwidth]{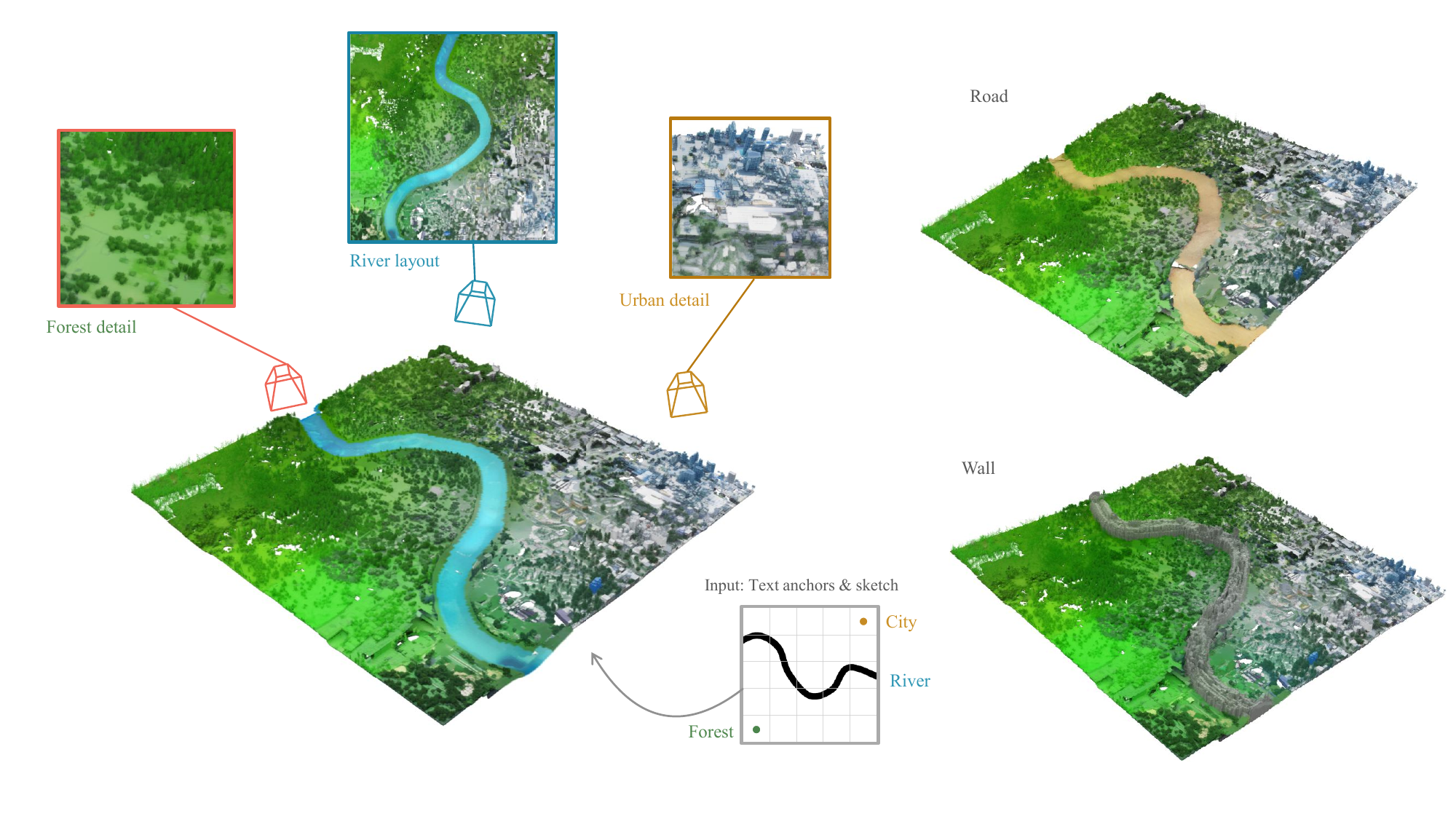}
\captionof{figure}{\textbf{AnchorWorld generates spatially controlled 3D worlds from sparse text anchors and optional sketches.} The main scene combines city and forest anchors with a river-path sketch; colored view markers link to forest and urban details and an overhead view of the river layout. Right: changing the structure prompt produces road and wall variants under the same anchor layout and path sketch. All scene images are rendered from generated 3D Gaussians.}
\label{fig:teaser}
\end{minipage}
\par\vspace{12pt}
}
\makeatother

\begin{document}
\raggedbottom
\setlength{\parskip}{0pt}
\setlength{\textfloatsep}{11pt plus 1pt minus 2pt}
\setlength{\dbltextfloatsep}{10pt plus 1pt minus 2pt}
\setlength{\floatsep}{8pt plus 1pt minus 2pt}
\setlength{\dblfloatsep}{7pt plus 1pt minus 2pt}
\setlength{\intextsep}{8pt plus 1pt minus 2pt}
\setlength{\abovecaptionskip}{5pt}
\setlength{\belowcaptionskip}{0pt}
\setlength{\abovedisplayskip}{7pt plus 1pt minus 2pt}
\setlength{\belowdisplayskip}{6pt plus 1pt minus 2pt}
\setlength{\abovedisplayshortskip}{2pt plus 1pt}
\setlength{\belowdisplayshortskip}{2pt plus 1pt minus 1pt}
\maketitle

\begin{abstract}
3D world generation aims to create coherent, explorable 3D environments from sparse high-level inputs such as text prompts or spatial layouts, supporting applications including immersive content creation, virtual reality, and autonomous driving simulation. Recent works have scaled pretrained 3D asset generators to worlds by composing local assets or coordinating overlapping windows, reducing reliance on scene-level training data. However, multi-prompt spatial control remains challenging because existing fusion strategies do not explicitly model feature correspondences between prompts: they either assume that matching sequence positions imply semantic correspondence or blend independently computed predictions. Local decoding of overlapping regions can also cause inconsistent Gaussian parameters and boundary artifacts. To address these limitations, we propose \method, a training-free framework for spatially controllable 3D world generation from sparse text anchors, integrating three key components:
\textbf{1) Spatial token transport:} We represent contextual tokens as empirical distributions and compute spatially weighted Wasserstein barycenters to establish feature-level correspondences between prompts. \textbf{2) Stage-specific world generation:} We use transported conditions for sparse-structure generation and prediction blending for structured-latent generation, while overlapping windows update a shared world state. An optional module composes sketch-guided structures between the two stages. \textbf{3) Coordinated Gaussian decoding:} We align local outputs by world voxel and Gaussian slot, pool raw predictions before nonlinear conversion, and redistribute opacity among overlapping copies.
Experiments on diverse multi-anchor scenes demonstrate faithful regional control, coherent semantic transitions, and consistent decoding across overlapping regions.
\end{abstract}

\section{Introduction}
\label{sec:intro}
3D world generation transforms sparse high-level creative intent into coherent, explorable environments, offering an alternative to labor-intensive world building for games, film production, virtual reality, and autonomous driving simulation. Its practical value depends not only on visual plausibility, but also on whether users can determine how the resulting world is organized. A useful interface should let them specify what appears in each region and how neighboring regions connect. For instance, a city-to-forest layout requires both recognizable regional content and a believable transition across the intervening space (Fig.~\ref{fig:teaser}). Pretrained object generators~\cite{xiang2025trellis,xiang2025trellis2} provide strong geometry and appearance priors, but their fixed local domains do not specify how several text conditions should interact across a larger space.

Existing approaches to 3D world generation broadly follow three routes. The first lifts pretrained image or video generators into 3D through view generation, inpainting, and reconstruction~\cite{hollein2023text2room,chung2023luciddreamer,yu2024wonderjourney,yu2025wonderworld}. The second directly trains scene-level 3D generators, offering stronger geometric consistency but relying on scene datasets and their domain coverage~\cite{wu2024blockfusion,meng2025lt3sd,ren2024xcube,lee2024semcity}. The third reuses pretrained 3D asset generators to build worlds without scene-level training, through asset composition, overlapping-window generation, or map- and agent-based control~\cite{engstler2025syncity,chen2025trellisworld,chung2026map2world,guo2026worldclaw}.

When multiple prompts influence the same region, their influences can be combined at the condition or prediction level. At the condition level, indexwise interpolation constructs a joint condition by blending tokens at identical sequence positions. A simple input-level baseline is to linearly interpolate the prompt embeddings~\cite{zhang2024diffmorpher}. This uses position as a proxy for correspondence, even though a content token in one prompt may be paired with an unrelated token or padding in another. At the prediction level, prediction blending~\cite{liu2022composable,bartal2023multidiffusion} averages velocity predictions computed separately for each prompt, avoiding index-based pairing but not constructing a joint condition. In both cases, token correspondences are not inferred from the features themselves.

To address this limitation, we construct each local condition as a spatially weighted Wasserstein barycenter of anchor token distributions. We treat each anchor prompt as an empirical distribution of contextual token features. Optimal transport (OT) establishes feature-based correspondences between these distributions instead of pairing tokens by sequence position, while the barycenter minimizes the weighted sum of Wasserstein distances to all anchor distributions. It therefore provides an intermediate condition that accounts for their collective geometry rather than averaging tokens at identical indices~\cite{agueh2011barycenters,tang2026barybind}.

Building on this anchor-based formulation, \method integrates three components. \textbf{1) Spatial Token Transport (STT)} computes a spatially weighted Wasserstein barycenter of the anchor token distributions for each local window to control regional content and transitions between anchors. \textbf{2) Stage-specific Shared-world Generation (SSG)} decouples generation into structure and feature stages with different fusion mechanisms. Transported conditions guide sparse-structure (SS) generation, optional sketch-guided composition inserts extended structures between stages, and prompt-conditioned velocity predictions are blended during structured-latent (SLAT) generation. All stages update a shared world state across overlapping windows. \textbf{3) Coordinated Gaussian Decoding (CGD)} aligns local outputs by world voxel and Gaussian slot, pools preactivation predictions before nonlinear conversion, and redistributes opacity among overlapping copies.

Our experiments show that \method produces coherent regional content and global semantic transitions from sparse anchors while remaining efficient. Against existing tile-based generators, it also gives more continuous regions and smoother transitions across anchors, rather than a patchwork of independently generated tiles (Fig.~\ref{fig:external_comparison}).

Our contributions are:
\begin{itemize}
    \item We formulate sparse-anchor conditioning as spatially weighted Wasserstein barycenters of token distributions and derive its two-anchor displacement interpolation.
    \item We develop a training-free, stage-specific shared-world pipeline with optional sketch-guided structure composition.
    \item We introduce preactivation pooling and coverage-preserving opacity for coordinated Gaussian decoding, together with controlled comparisons that separate token correspondence from the stage at which fusion occurs. \method enables coherent global semantic transitions under sparse-anchor control, maintaining comparable anchor fidelity and regional specificity while reducing generation time relative to prediction blending.
\end{itemize}

\section{Related Work}
\label{sec:related}
\paragraph{World generation from image and video priors.}
These methods lift pretrained image or video models into 3D. Text2Room and LucidDreamer use generated views and depth to build textured meshes or Gaussian scenes, while WonderJourney and WonderWorld extend scenes through progressive or interactive generation~\cite{hollein2023text2room,chung2023luciddreamer,yu2024wonderjourney,yu2025wonderworld}. Video diffusion also supports camera-controlled view synthesis, as in StreetCrafter~\cite{yan2024streetcrafter}. These approaches benefit from strong appearance priors, but reconstruction errors and view inconsistencies can accumulate during expansion.

\paragraph{Scene-native 3D generation.}
Scene-native methods learn scene distributions directly in 3D. BlockFusion expands latent tri-planes, LT3SD uses hierarchical latent trees, XCube uses sparse voxel hierarchies, and SemCity generates urban scenes with semantic triplanes~\cite{wu2024blockfusion,meng2025lt3sd,ren2024xcube,lee2024semcity}. Such models improve geometric consistency and make spatial layout explicit, but require scene-level training data and are constrained by dataset scale and domain coverage. We instead reuse a frozen object generator without scene-level training.

\paragraph{World construction from pretrained 3D generators.}
Pretrained object generators such as TRELLIS, CLAY, and TRELLIS.2 provide local geometry and appearance priors without scene-level training~\cite{xiang2025trellis,zhang2024clay,xiang2025trellis2}. SynCity composes regions with contextual inpainting, TRELLISWorld coordinates overlapping denoising windows, Map2World uses segment maps for regional control, and WorldClaw uses agents for terrain construction and asset placement~\cite{engstler2025syncity,chen2025trellisworld,chung2026map2world,guo2026worldclaw}. \method instead uses sparse text anchors and optional sketches. We replace indexwise embedding interpolation with feature transport~\cite{zhang2024diffmorpher,guo2024smooth}, and build on conditional prediction blending and coordinated diffusion~\cite{liu2022composable,bartal2023multidiffusion}. Our implementation builds on MorphAny3D's TRELLIS fork, but addresses multi-anchor worlds rather than object morphing~\cite{sun2026morphany3d}. We also pool overlapping Gaussian predictions before parameter conversion, unlike independent block-wise decoding~\cite{lin2024vastgaussian,liu2024citygaussian}.

\paragraph{Wasserstein barycenter.}
A Wasserstein barycenter averages distributions by minimizing the weighted sum of Wasserstein distances to them~\cite{agueh2011barycenters,cuturi2014barycenters}. It therefore uses transport geometry to combine distributions jointly, rather than averaging elements at fixed positions. This idea has been used for texture mixing and, in BaryBind, as a shared geometric center for multimodal alignment~\cite{rabin2011texture,tang2026barybind}. We use it for a different purpose: each local window receives a spatially weighted barycenter of prompt-token distributions, providing a joint condition for multi-anchor structure generation.

\section{Method}
\label{sec:method}
\subsection{Overview and Shared World Representation}
\label{sec:overview}
\begin{figure*}[t]
\vspace{-4pt}
\centering
\includegraphics[width=\textwidth]{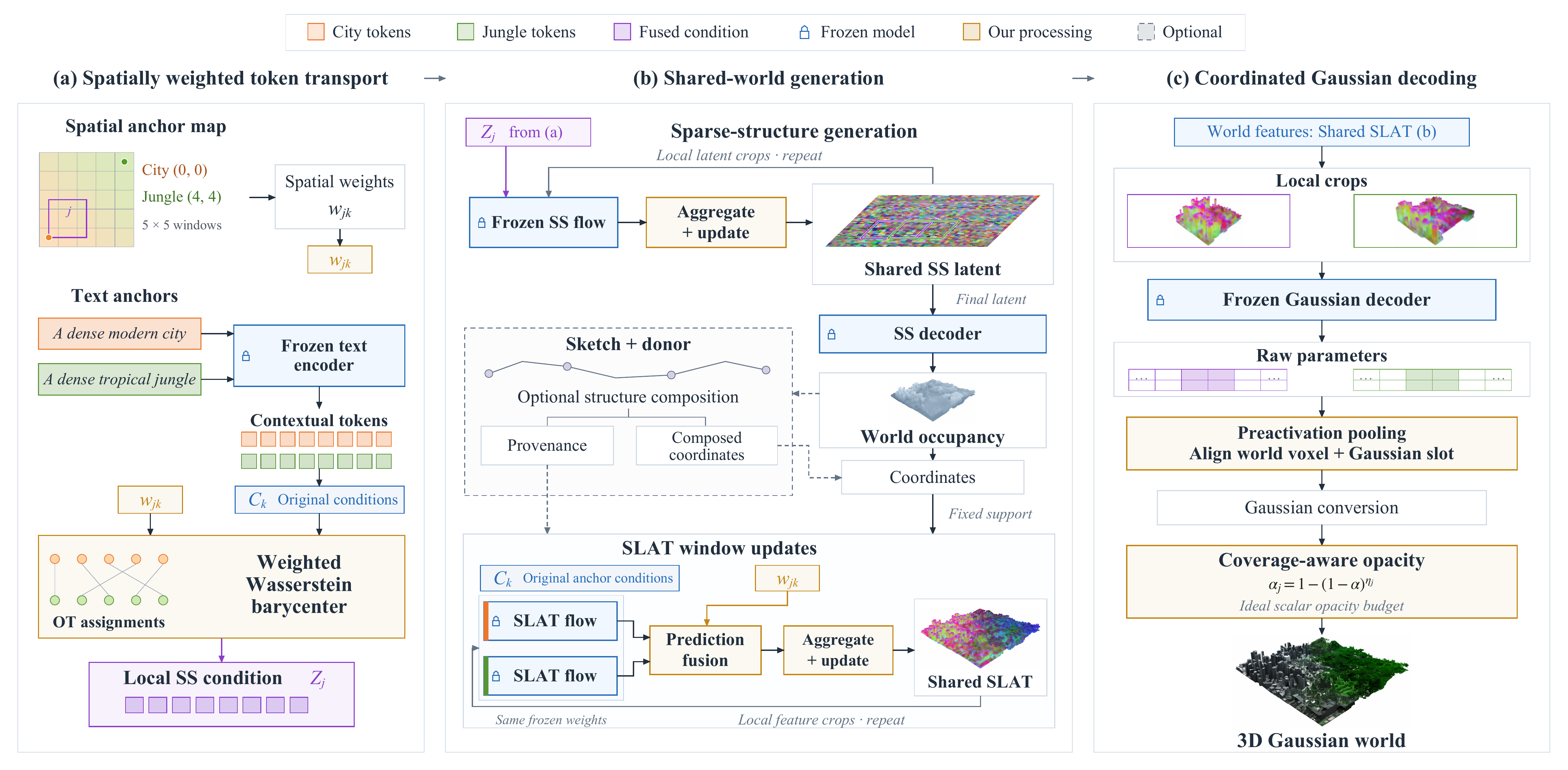}
\caption{\textbf{AnchorWorld overview.} (a) Spatially weighted token transport constructs one barycenter condition per sparse-structure (SS) window. (b) Overlapping SS and structured-latent (SLAT) windows update shared world states; SLAT fuses predictions under the original anchor conditions. The dashed branch optionally composes sketch-guided structures. (c) Raw decoder outputs are aligned by world voxel and Gaussian slot, pooled before nonlinear conversion, and assigned coverage-aware opacity. Matching tensor labels denote reused inputs; local loops denote repeated window updates. The map, intermediate states, crops, and final render use the city--jungle OB run ($5\times5$, seed 314). SS colors show PCA of height-averaged latent features; global and local SLAT views share one PCA mapping. Occupied voxels are colored by height; prompts are abbreviated.}
\label{fig:framework}
\end{figure*}

The input is a set of $K$ text anchors $\{(\mathbf a_k,p_k)\}_{k=1}^{K}$, where $\mathbf a_k\in\R^2$ is a ground-plane location and $p_k$ is a prompt. A frozen CLIP ViT-L/14 text encoder~\cite{radford2021clip} maps each prompt to contextual tokens $C_k=[\mathbf c_{k1},\ldots,\mathbf c_{kT}]^\top\in\R^{T\times d}$. Every prompt is padded to $T=77$ tokens, with $d=768$. An optional raster guide specifies the paths of extended structures. The output is one 3D Gaussian world. Figure~\ref{fig:framework} gives an overview.

We use a frozen, flow-based two-stage generator~\cite{xiang2025trellis,lipman2023flow}. The sparse-structure (SS) stage denoises a $16^3$ latent grid for each $64^3$-voxel domain and decodes the occupied voxel coordinates $\mathcal X$. The structured-latent (SLAT) stage generates a feature $\mathbf h(\mathbf x)$ at each $\mathbf x\in\mathcal X$, which a Gaussian decoder converts into explicit primitives; these features affect both appearance and fine geometry.

Overlapping windows $\{\Omega_j\}_{j=1}^{J}$ cover the world, where $\Omega_j\subset\mathbb Z^3$ is the set of voxel coordinates covered by window $j$, and $\mathbf o_j\in\R^3$ is its center. Each window retains the pretrained model's local domain of $64^3$ occupancy voxels. The SS state is a shared dense world latent, while the SLAT state is indexed by shared occupied world coordinates. A restriction operator $R_j$ selects the state entries covered by $\Omega_j$, leaves their feature values unchanged, and translates their coordinates by the window origin into the pretrained model's local frame.

Let $\pi:\R^3\to\R^2$ project a 3D world position onto its 2D ground-plane coordinates. The influence of anchor $k$ on window $j$ at stage $s\in\{\mathrm S,\mathrm L\}$ is
\begin{equation}
 w_{jk}^{(s)}=
 \frac{\exp\!\left(-\|\pi(\mathbf o_j)-\mathbf a_k\|_2^2/(2\sigma_s^2)\right)}
 {\sum_{r=1}^{K}\exp\!\left(-\|\pi(\mathbf o_j)-\mathbf a_r\|_2^2/(2\sigma_s^2)\right)}.
 \label{eq:anchor_weights}
\end{equation}
Here, $\mathrm S$ and $\mathrm L$ denote the SS and SLAT stages, respectively. All anchor positions, window centers, and bandwidths are expressed in the same planar world coordinates. In our reference configuration, the weights are computed at the window center and held constant within the window; $\sigma_s$ controls the spatial reach of each prompt. Anchor locations are not forced to have one-hot weights.

We distinguish these anchor weights from the overlap weights $b_j$ used for sampling (Eq.~\eqref{eq:overlap}), the decoder pooling weights $d_j$ (Eq.~\eqref{eq:logit_pool}), and the opacity weights $\eta_j$ (Eq.~\eqref{eq:opacity}).

\subsection{Spatially Weighted Token Transport}
\label{sec:ot}
\paragraph{Conditions as empirical token measures.}
For any condition $C=[\mathbf c_1,\ldots,\mathbf c_T]^\top\in\R^{T\times d}$, we define its empirical token measure as $\mu_C=\frac1T\sum_i\delta_{\mathbf c_i}$, where $\delta_{\mathbf c_i}$ denotes a Dirac unit mass at token feature $\mathbf c_i$. We represent each anchor condition and the fused condition to be constructed for each window in the same way:
\begin{equation}
 \mu_k=\frac{1}{T}\sum_{i=1}^{T}\delta_{\mathbf c_{ki}},
 \qquad
 \nu_j=\frac{1}{T}\sum_{i=1}^{T}\delta_{\mathbf z_{ji}},
\end{equation}
where $\mu_k$ represents anchor $k$, $\nu_j$ represents the fused condition for window $j$, and $\mathbf z_{ji}\in\R^d$ is its $i$th support vector. Our goal is to optimize the support matrix $Z_j=[\mathbf z_{j1},\ldots,\mathbf z_{jT}]^\top$ of $\nu_j$. These measures include all 77 positions, including special and padding tokens. Padding positions can carry prompt information through causal CLIP and remain part of the generator condition, so we retain them while evaluating their effect on transport separately.

\paragraph{Compatibility with cross-attention.}
This set-based representation matches how the generator reads text conditions. For a projected 3D latent query $\mathbf q\in\R^{d_h}$ and condition $C$ with empirical measure $\mu_C$, a standard attention head computes
\begin{equation}
\begin{aligned}
 \mathrm{Attn}(\mathbf q;C)&=
 \frac{\mathbb E_{\mathbf c\sim\mu_C}\!\left[\kappa_{\mathbf q}(\mathbf c)\,W_V\mathbf c\right]}
      {\mathbb E_{\mathbf c\sim\mu_C}\!\left[\kappa_{\mathbf q}(\mathbf c)\right]},\\
 \kappa_{\mathbf q}(\mathbf c)&=e^{\mathbf q^\top W_K\mathbf c/\sqrt{d_h}}.
\end{aligned}
 \label{eq:attn_measure}
\end{equation}
Here, $W_K,W_V\in\R^{d_h\times d}$ are key and value projections, $d_h$ is the head dimension, $\kappa_{\mathbf q}$ is the unnormalized attention score, and $\mathbb E_{\mathbf c\sim\mu_C}$ averages over condition tokens. This ratio is softmax attention, so permuting condition tokens leaves the output unchanged. Word-order information is already encoded in the contextual features; the sequence index plays no direct role in cross-attention.

This representation distinguishes three fusion rules. Indexwise interpolation, $Z_j^{\mathrm{lin}}=\sum_k w_{jk}^{(\mathrm S)}C_k$, pairs tokens by sequence position. A measure mixture $\sum_k w_{jk}^{(\mathrm S)}\mu_k$ preserves the original tokens and can be implemented by concatenating them with log-weight attention biases. A Wasserstein barycenter instead moves support points along feature-based correspondences.

\paragraph{Spatially weighted barycenter.}
For window $j$, we consider the objective
\begin{equation}
 Z_j^*\in\argmin_{Z_j\in\R^{T\times d}}
 \sum_{k=1}^{K}w_{jk}^{(\mathrm S)}W_2^2(\nu_j,\mu_k).
 \label{eq:barycenter}
\end{equation}
Here, $W_2^2$ is the squared 2-Wasserstein distance and $Z_j^*$ is a minimizing support. With squared Euclidean feature distance, each transport term is
\begin{equation}
 W_2^2(\nu_j,\mu_k)=\min_{P\in\mathcal U_T}
 \sum_{i,l}P_{il}\|\mathbf z_{ji}-\mathbf c_{kl}\|_2^2,
 \label{eq:transport}
\end{equation}
where $i,l$ index tokens and $P_{il}\geq0$ is the mass transported from $\mathbf z_{ji}$ to $\mathbf c_{kl}$. The set $\mathcal U_T=\{P\geq0:P\mathbf1=P^\top\mathbf1=\mathbf1/T\}$ enforces uniform row and column masses, with $\mathbf1$ denoting the all-ones vector. Spatial weights determine each anchor's contribution to the barycenter~\cite{agueh2011barycenters,peyre2019computationalot}. For equal-length, uniform token measures, an optimal plan is a permutation matrix divided by $T$.

\paragraph{Computing the barycenter.}
For $K=2$ with weights $(1-w,w)$, let $\sigma^*$ be an optimal one-to-one assignment between $C_1$ and $C_2$, so $\mathbf c_{2\sigma^*(i)}$ is matched to $\mathbf c_{1i}$. Suppressing the window index, a global minimizer of Eq.~\eqref{eq:barycenter} is
\begin{equation}
 \mathbf z_i^*=(1-w)\,\mathbf c_{1i}+w\,\mathbf c_{2\sigma^*(i)},\qquad i=1,\ldots,T.
 \label{eq:two_anchor}
\end{equation}
This is McCann's displacement interpolation~\cite{mccann1997convexity,agueh2011barycenters}. Since $\sigma^*$ is independent of $w$, all two-anchor windows can share the same correspondence. Indexwise interpolation replaces $\sigma^*$ with the identity and thus isolates the effect of transport matching.

For $K\geq3$, the free-support problem is nonconvex and generally has no closed-form solution~\cite{peyre2019computationalot}. In practice, our implementation uses an iterative solver for all $K$. Starting from $Z_j^{(0)}=Z_j^{\mathrm{lin}}$, we alternate Hungarian matching~\cite{kuhn1955hungarian} with the support update
\begin{equation}
 \mathbf z_{ji}^{(r+1)}=
 \sum_{k=1}^{K}w_{jk}^{(\mathrm S)}\,T
 \sum_{l=1}^{T}(P_{jk}^{(r)})_{il}\mathbf c_{kl},
 \label{eq:support_update}
\end{equation}
where $r$ is the iteration index and $P_{jk}^{(r)}$ matches the current support $Z_j^{(r)}$ to $C_k$. The factor $T$ cancels the row mass $1/T$, leaving a spatially weighted average of matched tokens. Iterations stop at a relative Frobenius change below $10^{-6}$ or after 50 iterations.

\paragraph{Conditioning the SS model.}
For each window, we compute $Z_j$ once before SS sampling and use it as the sole text condition at every denoising step. Different windows use different conditions, but their predictions are coordinated through the shared world state. SS therefore needs only one conditional network evaluation per window and step, regardless of $K$, although OT preprocessing still depends on the number of anchors.

\subsection{Stage-Specific Fusion and Joint Sampling}
\label{sec:sampling}
For sparse structure, each window uses its transported condition:
\begin{equation}
 \mathbf u_j^{(\mathrm S)}(t)=
 v_\theta^{(\mathrm S)}(R_j\mathbf z_t,t,Z_j).
\end{equation}
For structured latents, we instead blend predictions from the original prompts:
\begin{equation}
 \mathbf u_j^{(\mathrm L)}(t)=\sum_{k=1}^{K}w_{jk}^{(\mathrm L)}
 v_\theta^{(\mathrm L)}(R_j\mathbf h_t,t,C_k).
 \label{eq:slat_blend}
\end{equation}
Here, $v_\theta^{(\mathrm S)}$ and $v_\theta^{(\mathrm L)}$ are the frozen flow models, $\mathbf z_t$ and $\mathbf h_t$ are their noisy world states at time $t$, and $\mathbf u_j^{(\mathrm S)}$ and $\mathbf u_j^{(\mathrm L)}$ are the conditional velocity predictions. Thus, OT constructs one condition per SS window, while SLAT blends velocities on the fixed occupancy. For controlled comparisons, we denote SS/SLAT fusion by two letters: B for prediction blending and O for token OT. BB is the all-blending baseline, OB is our reference configuration, and BO and OO provide the stage-swap and all-OT controls. The BO and OO variants in Tab.~\ref{tab:ablation} evaluate this stage-specific choice.

We follow the original TRELLIS classifier-free guidance, Euler integration, and time rescaling~\cite{xiang2025trellis,ho2022cfg}. All windows read the same world state before each simultaneous (Jacobi) update. The overlap weights are
\begin{equation}
 b_j(\mathbf x)=
 \frac{\ind[\mathbf x\in\Omega_j]G_j(\mathbf x)}
 {\sum_m\ind[\mathbf x\in\Omega_m]G_m(\mathbf x)}.
 \label{eq:overlap}
\end{equation}
Here, $G_j$ is the local Gaussian kernel, and the weights are normalized over windows covering world position $\mathbf x$. The guided local velocities $\widehat{\mathbf v}_j$ are pooled into $\overline{\mathbf v}_t$, which updates the shared stage state $\mathbf s_t$ at consecutive integration times $t_n$ and $t_{n+1}$:
\begin{align}
 \overline{\mathbf v}_t(\mathbf x)&=\sum_j b_j(\mathbf x)\widehat{\mathbf v}_j(t,\mathbf x),\\
 \mathbf s_{t_{n+1}}&=\mathbf s_{t_n}-(t_n-t_{n+1})\overline{\mathbf v}_{t_n}.
 \label{eq:jacobi}
\end{align}
The SS decoder runs once on the full world latent, and $\mathcal X$ contains voxels with positive occupancy logits. SLAT initial noise is drawn on a dense world grid and gathered at these shared coordinates.

\subsection{Optional Sketch-Guided Structure Composition}
\label{sec:topo}
Sparse anchors do not specify exact routes of extended structures, so an optional sketch module adds them between SS and SLAT. The guide supplies a skeleton and width; multiple donors per concept provide robust height statistics and reusable segments. Construction uses measured geometry rather than concept labels: near-flat donors (90th-percentile ground-relative column-top deviation $<2$ voxels) use a ground-adapted surface; otherwise, the donor's height tail relative to the environment selects raised segment assembly along guide tangents or recessed surface carving.

The composed occupancy carries per-voxel environment/concept provenance for SLAT routing. Let $q_c(\mathbf x)\geq0$ be concept $c$'s routed influence, including a narrow transition shell, and $\rho(\mathbf x)=\min(1,\sum_c q_c(\mathbf x))$ the total concept influence. The conditional prediction is
\begin{equation}
 \mathbf u(\mathbf x)=(1-\rho)\mathbf u_E(\mathbf x)
 +\rho\sum_c\frac{q_c(\mathbf x)}{\sum_r q_r(\mathbf x)}\mathbf u_c(\mathbf x),
 \label{eq:provenance}
\end{equation}
where $\mathbf u_E$ and $\mathbf u_c$ are environment and concept velocities. A zero denominator removes the concept term; recessed boundary shells use $\mathbf u_E$, and guidance follows.

Two-pass generation adds concept features while protecting the environment: Pass A establishes environment-only reference features, and Pass B applies provenance-routed conditions on the same coordinates. After each Pass-B Jacobi step, protected environment features are reset to a time-matched interpolation of Pass-A clean features and fixed initial noise, matching Pass A at the final time; decoder context can still alter appearance. The module supports only single-layer, ground-guided structures, and donor or discretization errors can create gaps, so the target topology is not well guaranteed.

\subsection{Coordinated Gaussian Decoding}
\label{sec:decode}
\paragraph{Why local decoding can disagree.}
The Gaussian decoder operates on local $64^3$ domains. A shared world voxel is decoded under different window contexts, which can produce different Gaussian parameters and visible seams.

\paragraph{Pooling before parameter conversion.}
Each voxel produces 32 Gaussian slots with shared deterministic offset patterns. Let $\boldsymbol\ell_j(\mathbf x)$ be the raw output for voxel $\mathbf x$ in window $j$. We align outputs by world voxel and slot, then pool them:
\begin{equation}
 \overline{\boldsymbol\ell}(\mathbf x)=
 \frac{\sum_{j:\mathbf x\in\Omega_j}d_j(\mathbf x)\boldsymbol\ell_j(\mathbf x)}
 {\sum_{j:\mathbf x\in\Omega_j}d_j(\mathbf x)},
 \label{eq:logit_pool}
\end{equation}
where $d_j(\mathbf x)=\exp[-\|\pi(\mathbf x-\mathbf o_j)\|_2^2/(2\sigma_D^2)]$ and $\sigma_D$ is the pooling bandwidth. The pooled vector is then converted into Gaussian parameters. Pooling precedes the nonlinear conversion, and fixed slots provide correspondence without matching Gaussian clouds.

\paragraph{Coverage-preserving opacity.}
Independent windows emit different predictions, whereas reference OB re-emits the pooled prediction in every covering window. Keeping full opacity in each copy overcovers, while linear scaling undercovers. Let $\eta_j(\mathbf p)$ be normalized soft-Voronoi weights at Gaussian center $\mathbf p$. For original opacity $\alpha$, copy $j$ receives
\begin{equation}
 \alpha_j=1-(1-\alpha)^{\eta_j(\mathbf p)}.
 \label{eq:opacity}
\end{equation}
If $\sum_j \eta_j(\mathbf p)=1$, then
\begin{equation}
 1-\prod_j(1-\alpha_j)
 =1-(1-\alpha)^{\sum_j \eta_j}=\alpha.
 \label{eq:opacity_identity}
\end{equation}
Thus, coincident copies recover $\alpha$ by partitioning its optical thickness; independent copies instead preserve their weighted optical thickness. After pooling, all copies are identical and coincident, so retaining one copy gives the same idealized coverage as emitting them all.

\section{Experiments}
\label{sec:experiments}
\subsection{Implementation and Evaluation Setup}
\label{sec:setup}
We use frozen TRELLIS text-large flow networks with SS and Gaussian decoders from TRELLIS image-large~\cite{xiang2025trellis}. Both stages use 25 integration steps, $\zeta=3$, and CFG strength $\gamma=7.5$. Windows cover $64^3$ occupancy voxels with planar stride 32 and one vertical layer; kernel standard deviations are 4 SS latent cells and 16 SLAT voxels. OB uses SS token OT, SLAT prediction blending with window-center weights, and pooled overlapping Gaussian emission with coverage-preserving opacity; the pooling bandwidth is $\sigma_D=16$ voxels. No scene-level training or decoder fine-tuning is used. Runs use an NVIDIA RTX 4090 24G and $512\times512$ evaluation renders.

The Grid3 benchmark uses a $3\times3$ window grid, $\sigma=40$, and six two-anchor, three three-anchor, and three four-anchor cases with city, forest, fields, and industrial semantics on diagonal or corner layouts. Four predeclared seed batches provide 12 seeds per case, 144 matched case--seed pairs per method, and 432 runs. Seeds are fixed before each batch; prompts, positions, world dimensions, initial noise, schedules, decoding, cameras, and postprocessing are matched within each case--seed group. Stage and decoder ablations use a separate $5\times5$ benchmark with $\sigma=80$ and 12 representative seed-2025 cases; their scores and runtimes are not mixed with Grid3 results.

\begin{figure*}[t]
\vspace{-2pt}
\centering
\includegraphics[width=\textwidth]{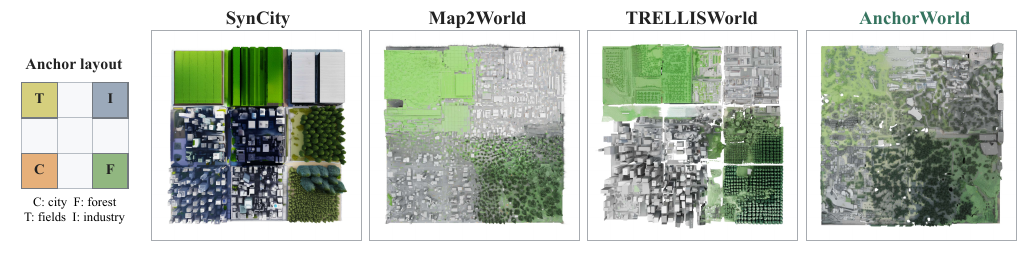}
\caption{\textbf{External comparison on a four-anchor layout.} Top views of SynCity, reproductions of Map2World and TRELLISWorld, and \method (OB) for the same city, forest, fields, and industrial anchors (seed 3403). The inset marks anchor positions.}
\label{fig:external_comparison}
\end{figure*}

Fig.~\ref{fig:external_comparison} shows one matched four-anchor example. SynCity uses its public implementation, with tile prompts derived from the same anchor semantics rather than an identical control interface. Map2World is official stage~1, TRELLISWorld is an independent reproduction, and \method is OB. All four panels use seed 3403. The comparison is qualitative and is separate from the aggregated Grid3 scores.

\subsection{Sparse-Anchor World Generation}
\label{sec:ot_exp}
\begin{figure*}[t]
\vspace{-6pt}
\centering
\includegraphics[width=\textwidth]{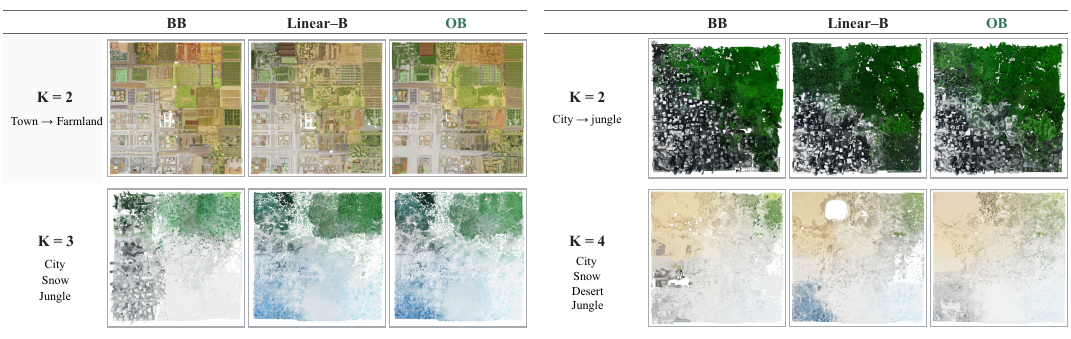}
\caption{\textbf{Sparse-anchor world generation in separate $5\times5$ runs.} Top-view matched BB, Linear--B, and OB results for town--farmland (seed 2025), city--jungle (314), city--snow--jungle (2025), and city--snow--desert--jungle (2025), ordered left to right and top to bottom. Examples are selected for visibility; Grid3 statistics retain every fixed case--seed pair.}
\label{fig:main_qualitative}
\end{figure*}

BB blends predictions at both stages, Linear--B uses SS indexwise interpolation, and OB is our reference configuration. Tab.~\ref{tab:main_results} aggregates all four seed batches. Fig.~\ref{fig:main_qualitative} shows selected top views from separate $5\times5$ runs, which do not affect the Grid3 evaluation. Matched Grid3 top views are shown in Fig.~\ref{fig:grid3_gallery}.

\begin{table}[t]
\centering
\small
\begin{tabular}{@{}lccc@{}}
\toprule
Method & AC $\uparrow$ & RS $\uparrow$ & Time (s)\\
\midrule
BB & 0.2120 & 0.5872 & 175.9\\
Linear--B & 0.2111 & 0.5686 & 150.1\\
OB (ours) & 0.2124 & 0.5756 & 146.6\\
\bottomrule
\end{tabular}
\caption{\textbf{Main comparison on the $3\times3$ benchmark.} Means over 144 case--seed pairs per method. AC is anchor-region CLIP similarity, RS is regional semantic specificity, and time is total run time.}
\label{tab:main_results}
\end{table}

\paragraph{Metrics and statistical analysis.}
AC averages CLIP ViT-L/14 cosine similarity between each anchor's fixed regional render and complete prompt, first over anchors and then case--seed pairs. Given similarities $s_{ij}$ to all anchor prompts, regional specificity is
\begin{equation}
\mathrm{RS}_i=\frac{\exp(s_{ii}/\tau)}{\sum_j\exp(s_{ij}/\tau)},\qquad \tau=0.01.
\end{equation}
RS measures semantic separability, not global layout. We report paired differences with 95\% percentile-bootstrap intervals over 10,000 case--seed resamples.

OB shows no statistically resolved quality gain. OB$-$BB differences are AC $0.0004$ $[-0.0022,0.0029]$ and RS $-0.0116$ $[-0.0397,0.0165]$; OB$-$Linear--B differences are AC $0.0013$ $[-0.0010,0.0036]$ and RS $0.0070$ $[-0.0185,0.0318]$. All intervals include zero. OB has the lowest mean total time, but superior anchor fidelity and specificity are not established.

\begin{figure*}[t]
\vspace{-4pt}
\centering
\includegraphics[width=\textwidth]{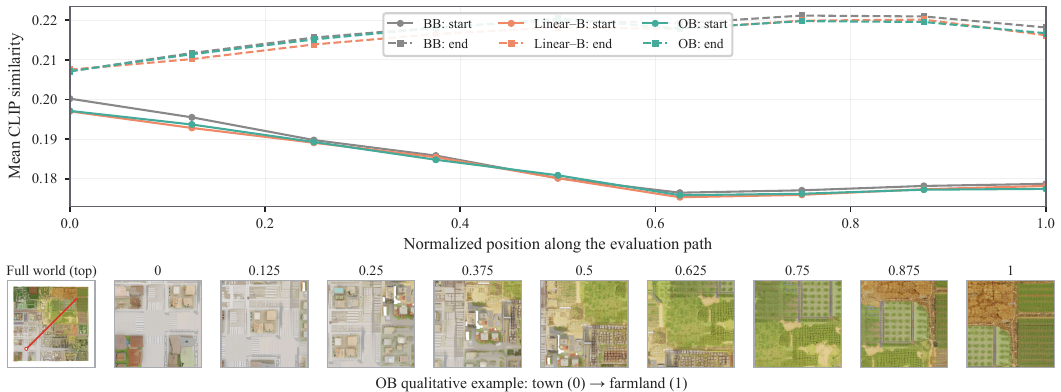}
\vspace{-6pt}
\caption{\textbf{Anchor-to-anchor transition analysis.} Top: mean CLIP similarities over all recorded Grid3 paths and 12 seeds; aggregate curves include every evaluation. Bottom: a separate qualitative illustration from the OB $5\times5$ town$\rightarrow$farmland run (case 03, seed 2025). The full world shows the projected path; nine equally spaced views use exported-world anchor centers and a shared camera height and field of view.}
\label{fig:transition_profiles}
\end{figure*}

\paragraph{Transition and tile-level analysis.}
Nine views along each anchor pair provide full renders, crops, and prompt similarities. Fig.~\ref{fig:transition_profiles} averages start- and end-prompt profiles over all paths. These curves are diagnostic: linearity is not assumed ideal, and low visibility or empty content can also produce smooth profiles.

We redecoded cached occupancy and SLAT from the first nine seeds and evaluated every tile in each $3\times3$ world. The nearest anchor supplies each tile's summary target; full tile-by-prompt matrices are retained. Adjacent-tile absolute changes are spatial diagnostics, not quality objectives. Tab.~\ref{tab:tile_semantics} shows close results: Linear--B has the highest tile RS, while OB has larger neighboring AC change and smaller RS change than BB, leaving the main conclusion unchanged.

\begin{table}[t]
\centering
\small
\setlength{\tabcolsep}{3pt}
\begin{tabular}{@{}lcccc@{}}
\toprule
Method & Tile AC $\uparrow$ & Tile RS $\uparrow$ & $\Delta$AC & $\Delta$RS\\
\midrule
BB & 0.1997 & 0.3723 & 0.0182 & 0.1414\\
Linear--B & 0.1990 & 0.3797 & 0.0184 & 0.1350\\
OB (ours) & 0.1986 & 0.3693 & 0.0191 & 0.1343\\
\bottomrule
\end{tabular}
\caption{\textbf{Tile-level semantic evaluation.} 108 results per method (nine seeds per case). $\Delta$AC and $\Delta$RS are mean absolute adjacent-tile changes, not higher-is-better metrics.}
\label{tab:tile_semantics}
\end{table}

\subsection{Mechanism and Decoder Analysis}
\label{sec:mechanism_decoder}
\paragraph{Transport diagnostics.}
Fig.~\ref{fig:ot_diagnostics} and Tab.~\ref{tab:ot_analysis} show that OT reassigns tokens and moves each window away from indexwise interpolation. The displacement is largest for two anchors, where every window shares one weight-independent matching, and it persists after padding tokens are removed. With three or four anchors, neighboring windows receive different matchings. For two anchors, the generic solver matches Eq.~\eqref{eq:two_anchor}. These feature correspondences supply the continuous anchor-to-anchor transitions.

\paragraph{Gaussian decoder coordination.}
On identical cached occupancy and SLAT, Fig.~\ref{fig:decoder_ablation} and Tab.~\ref{tab:decoder_results} separate pooling, opacity redistribution, and redundant emission. Pooling raw predictions before nonlinear conversion recovers interior detail lost by independent decoding, while boundary jump rises. Coverage-preserving opacity lowers that jump relative to linear weights and adds detail, at no resolved decode-time cost. Emitting every overlapping copy, as in OB, reaches the highest detail but further increases boundary jump, output size, and decode time. Detail therefore comes from pooling and overlapping copies, whereas smoother boundaries come from redistributing opacity.

Detailed dense-anchor, stage-fusion, structure, and scaling studies, together with the transport and decoder figures and tables, appear in Appendix~\ref{sec:additional_experiments}.

\section{Discussion and Limitations}
\label{sec:limitations}
Transport-based conditioning makes several assumptions that need direct testing. Euclidean distance between contextual tokens is not calibrated to semantic or visual distance between 3D scenes. An optimal assignment and a smooth anchor weight field therefore do not guarantee meaningful intermediate worlds. Uniform mass also gives padding positions the same nominal weight as content tokens. With three or more anchors, the alternating solver can depend on its initialization and converge to a local optimum. The best fusion rule may depend on both the prompt relationship and the generation stage; the stage-fusion results in Appendix~\ref{sec:stage_exp} do not establish a uniformly preferable assignment.

The spatial setup uses fixed local resolution and one vertical window layer. It supports neither arbitrary volumetric expansion nor exact placement of independently specified objects. Larger worlds require more windows and occupied features, so training-free generation does not imply constant cost. The structure module is sensitive to donor quality, raster resolution, terrain variation, and voxel discretization. High occupancy connectedness alone does not establish a usable road, a visibly continuous river, or a preserved branching topology.

At decoding, fixed slot indexing provides a practical correspondence but does not remove context-dependent ambiguity: the same slot need not play an identical role in every context. Opacity redistribution preserves an ideal scalar budget, while rendered results can still contain seams, missing regions, or excessive smoothing. Our evaluation covers a limited set of prompts, layouts, and generation settings. Broader generalization of the semantic, geometric, and efficiency findings remains to be established.

AC and RS assess regional semantics rather than traversability or geometric continuity. Boundary RGB jump should likewise be interpreted alongside interior detail and rendering cost, since smoothing can reduce boundary differences without improving the underlying geometry.

\section{Conclusion}
\label{sec:conclusion}
We presented \method, a training-free approach to spatially controlled 3D world generation. It constructs sparse-structure conditions as Wasserstein barycenters of anchor token distributions, whose two-anchor solution has a weight-independent optimal matching, and blends prompt-conditioned predictions during structured-latent generation. Preactivation pooling and coverage-preserving opacity coordinate local Gaussian decoding, while an optional sketch-guided module inserts extended structures. OT produces nontrivial token correspondences, but does not yield statistically resolved AC or RS gains over prediction blending. Coverage-preserving opacity reduces boundary jump relative to linear weighting, while overlapping pooled emission improves detail at additional output and decoding cost. OB achieves the lowest mean Grid3 generation time (146.6~s).

\clearpage
\appendix
\twocolumn[{
\centering
{\Large\bfseries AnchorWorld: Spatially Controllable 3D World Generation\\
via Optimal Transport\par}
\vspace{0.5em}
{\large\bfseries\itshape Supplementary Material\par}
\vspace{1.5em}
}]
\section{Additional Experimental Results}
\label{sec:additional_experiments}
This appendix supplements the Grid3 analysis with dense-anchor probes, stage-fusion and transport diagnostics, decoder coordination, sketch-guided composition, and computational cost.

\subsection{Denser Anchor Layouts}
\begin{figure*}[t]
\centering
\includegraphics[width=\textwidth]{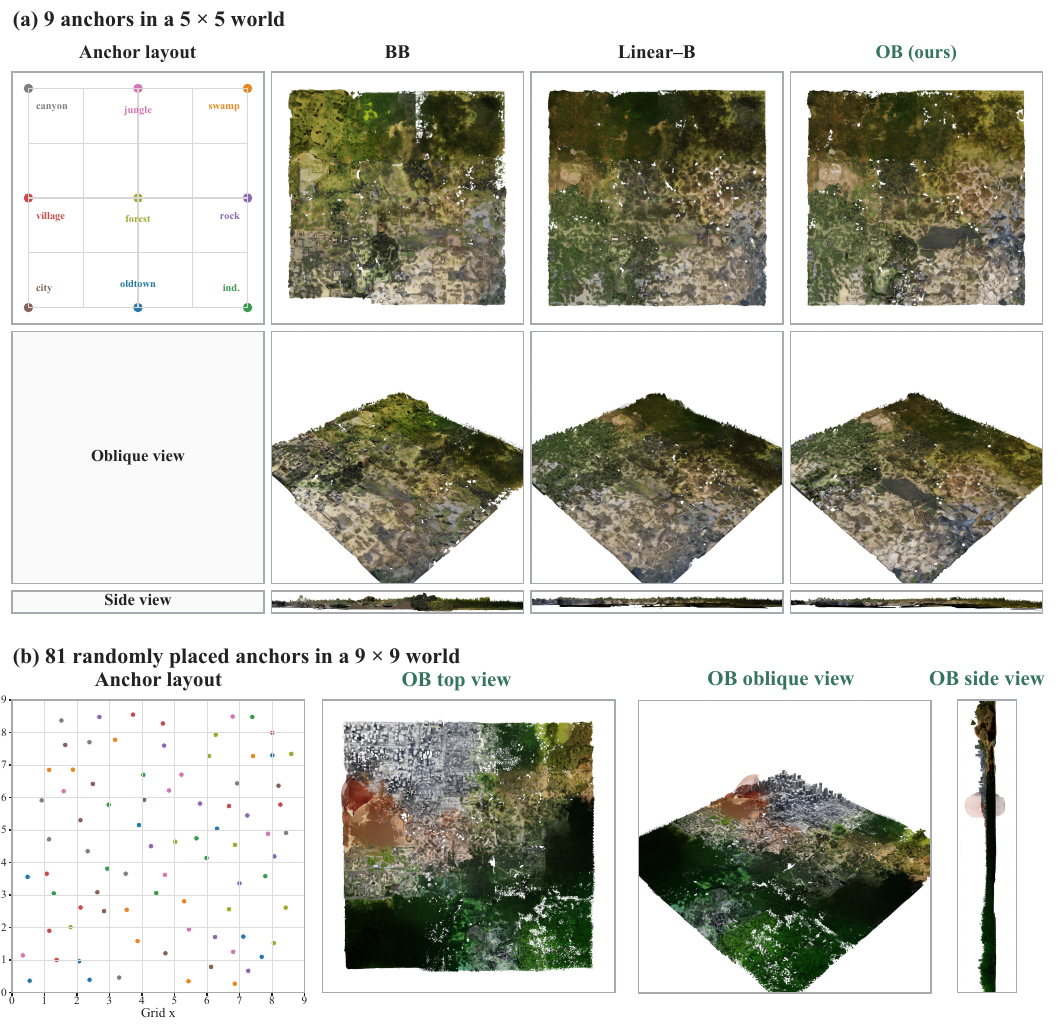}
\caption{\textbf{Dense-anchor probes.} (a) Nine anchors on a $3\times3$ pattern in a $5\times5$ world, comparing BB, Linear--B, and OB (seed 3403). Each method is shown as a top view, an oblique view, and a side view framed to the vertical extent of that world. (b) Eighty-one anchors sampled at continuous random positions in a $9\times9$ world with OB (seed 2025); colors indicate nine semantic types with nine anchors per type, using the same color for each type as in (a). Its oblique and side views use the same framing.}
\label{fig:dense_anchor}
\end{figure*}

When the layout grows past the four-anchor Grid3 cases, these probes test whether each anchor region still receives its assigned content.
A single-case K9 probe places nine anchors on a $3\times3$ pattern in a $5\times5$ world (seed 3403). OB obtains AC/RS of $0.1927/0.0927$, versus $0.2044/0.1267$ for BB and $0.2031/0.1018$ for Linear--B. An 81-anchor OB demo uses continuous random positions in a $9\times9$ world, with AC $0.1962$, RS $0.0135$, total time 5,216.3~s, and $\sigma=24$ for its higher density. Fig.~\ref{fig:dense_anchor} shows both layouts together with top, oblique, and side views of their generated worlds.

\subsection{Stage Selection and Transport Analysis}
\label{sec:stage_exp}
The two generation stages need not use the same fusion rule. Here, token transport and prediction blending are swapped between SS and SLAT.
BO applies prediction blending in SS and token OT in SLAT, whereas OO applies token OT in both stages. These variants are measured on 12 seed-2025 cases (Tab.~\ref{tab:ablation}).

\par\addvspace{0.5\baselineskip}
\noindent\begin{minipage}{\columnwidth}
\centering
\small
\begin{tabular}{@{}lccc@{}}
\toprule
Variant & AC $\uparrow$ & RS $\uparrow$ & Time (s)\\
\midrule
BB & 0.2140 & 0.6576 & 429.4\\
OB (ours) & 0.2161 & 0.6196 & 368.6\\
BO & 0.2159 & 0.6614 & 354.3\\
OO & 0.2180 & 0.6305 & 293.8\\
\bottomrule
\end{tabular}
\captionof{table}{\textbf{Stage-specific fusion ablation on 12 case--seed pairs.} Separate $5\times5$ benchmark with $\sigma=80$ and seed 2025.}
\label{tab:ablation}
\end{minipage}\par\addvspace{0.5\baselineskip}

OO has the highest AC and lowest time, and BO has the highest RS. Paired AC intervals are $[-0.0082,0.0122]$ for OB$-$BB, $[-0.0029,0.0071]$ for BO$-$BB, and $[-0.0034,0.0070]$ for OO$-$OB; RS intervals are $[-0.0996,0.0251]$, $[-0.0334,0.0419]$, and $[-0.0230,0.0504]$.
We use OB as the reference because the stages accept different inputs. Sparse structure receives one text condition per window and must lay out the geometry between anchors, so token transport supplies a single Wasserstein barycenter. The structured-latent stage textures an occupancy that is already fixed. Transporting again would mix anchor features inside every token before the network runs, so each forward pass would read a prompt the frozen model was not trained on. OB instead evaluates the original anchor prompts separately and blends their velocity predictions.

\begin{figure}[t]
\centering
\includegraphics[width=\columnwidth]{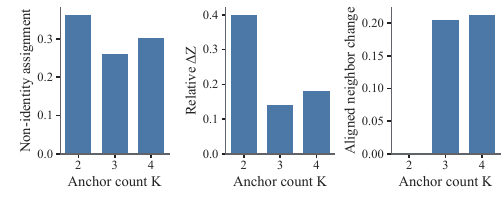}
\caption{\textbf{Transport mechanism diagnostics.} Non-identity assignment, relative condition change, and support-aligned neighboring-window change by anchor count.}
\label{fig:ot_diagnostics}
\end{figure}

\paragraph{Transport diagnostics.}
These measurements record the token assignments and the condition displacement produced by the solver as the anchor count changes.
Fig.~\ref{fig:ot_diagnostics} and Tab.~\ref{tab:ot_analysis} give the values summarized in Sec.~\ref{sec:mechanism_decoder}.

\par\addvspace{0.5\baselineskip}
\noindent\begin{minipage}{\columnwidth}
\centering
\scriptsize
\setlength{\tabcolsep}{3pt}
\begin{tabular}{@{}lccccc@{}}
\toprule
Anchors & Non-ID & $\Delta Z$ & Neighbor diff. & Iter. & OT ms/win\\
\midrule
$K=2$ & 0.363 & 0.399 & 0.000 & 1.00 & 9.38\\
$K=3$ & 0.262 & 0.141 & 0.205 & 3.24 & 77.01\\
$K=4$ & 0.302 & 0.180 & 0.212 & 3.89 & 102.96\\
\bottomrule
\end{tabular}
\captionof{table}{\textbf{Offline transport diagnostics on 12 cases.} Non-ID and neighbor differences are fractions; averages are computed per case and grouped by anchor count.}
\label{tab:ot_analysis}
\end{minipage}\par\addvspace{0.5\baselineskip}

Non-identity fractions are $0.363$, $0.262$, and $0.302$ for $K=2,3,4$, with $\Delta Z$ values $0.399$, $0.141$, and $0.180$. Restricting the analysis to content tokens gives non-identity fractions $0.387$, $0.213$, and $0.314$ and $\Delta Z$ values $0.506$, $0.172$, and $0.235$, despite approximately 40--57\% padding. For $K=2$, the generic solver matches Eq.~\eqref{eq:two_anchor} with maximum relative Frobenius error $3.90\times10^{-8}$.
The solver therefore reassigns tokens instead of preserving sequence order, and the fused condition moves farthest from indexwise interpolation when two anchors share one weight-independent matching. With three or four anchors, neighboring windows receive different matchings; removing padding tokens leaves both the reassignment and the displacement in place.

\subsection{Gaussian Decoder Coordination}
\label{sec:decode_exp}
\begin{figure*}[t]
\centering
\includegraphics[width=\textwidth]{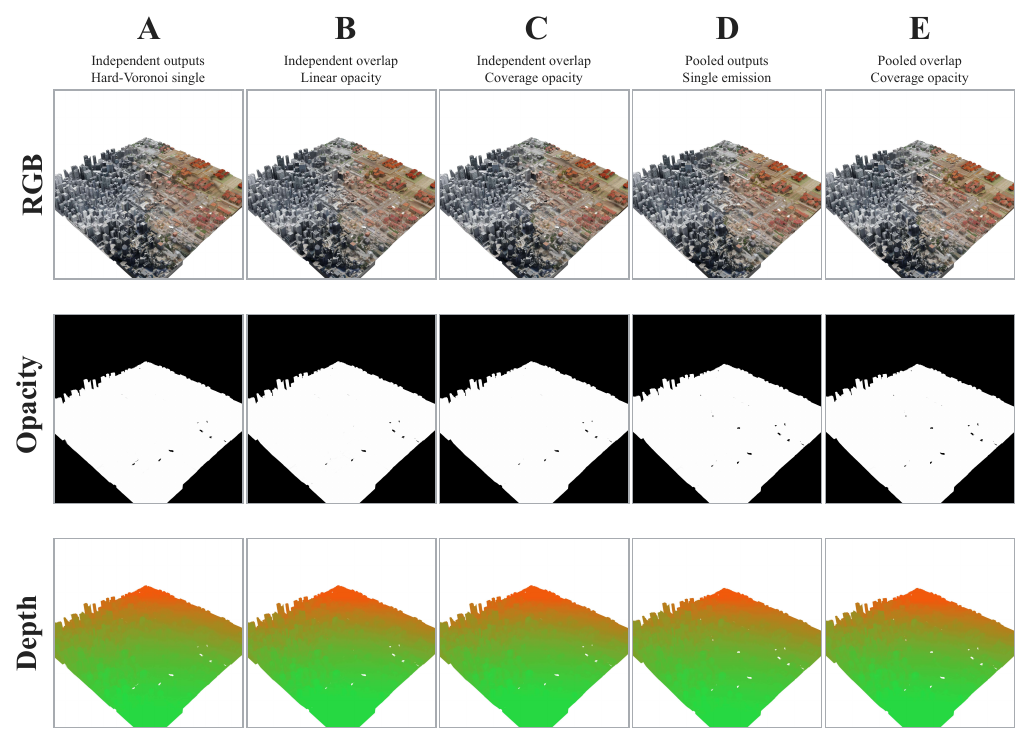}
\caption{\textbf{Decoder coordination on an identical latent state.} RGB, opacity, and depth for A--E (case 01, seed 2025); Tab.~\ref{tab:decoder_results} aggregates all 12 cached latents.}
\label{fig:decoder_ablation}
\end{figure*}

With the latent held fixed, pooling, opacity redistribution, and overlapping emission are compared by boundary appearance, interior detail, and decoding cost.
Independent decoding converts the shared SLAT separately within each local window. For hard-Voronoi single emission, each Gaussian is retained only from the covering window with the nearest ground-plane center, with ties assigned to the lower-index window. Using identical cached occupancy and SLAT for each of 12 cases, we compare (A) independent outputs with hard-Voronoi single emission; (B) independent overlapping emission with linear opacity weights; (C) independent overlapping emission with Eq.~\eqref{eq:opacity}; (D) pooled outputs with single emission; and (E) pooled overlapping emission with Eq.~\eqref{eq:opacity}. A versus D isolates pooling, B versus C opacity redistribution, and D versus E redundant pooled emission. All 60 decoding runs reuse cached structure and features without resampling. Fig.~\ref{fig:decoder_ablation} shows a matched example, and Tab.~\ref{tab:decoder_results} summarizes all 12 cached latents.

D$-$A increases boundary jump by $2.7944$ (95\% CI $[2.1061,3.4805]$) and detail by $129.52$ $[87.78,174.90]$. C$-$B changes boundary jump by $-0.9320$ $[-1.1699,-0.6785]$ and increases detail by $29.94$ $[12.71,46.13]$, with no resolved decode-time difference. E$-$D adds $130.22$ detail $[85.75,188.40]$ but increases boundary jump by $0.4238$ $[0.2464,0.6907]$ and decode time by $85.74$~s $[70.68,101.10]$.

\begin{table}[t]
\centering
\scriptsize
\setlength{\tabcolsep}{2.5pt}
\begin{tabular}{@{}lccccc@{}}
\toprule
Cond. & Boundary $\downarrow$ & Detail & Decode (s) & Gauss. (M) & Pruned (M)\\
\midrule
A & 15.6558 & 1014.73 & 72.6 & 5.225 & 0.000\\
B & 16.2553 & 1027.88 & 142.6 & 13.573 & 0.718\\
C & 15.3233 & 1057.82 & 143.0 & 13.687 & 0.603\\
D & 18.4502 & 1144.25 & 88.3 & 5.126 & 0.098\\
E & 18.8741 & 1274.48 & 174.0 & 13.424 & 0.867\\
\bottomrule
\end{tabular}
\caption{\textbf{Cached-latent decoder ablation.} Boundary is mean RGB jump at window boundaries; detail is interior Laplacian energy. Means over 12 cases.}
\label{tab:decoder_results}
\end{table}

Pooled overlapping emission (E), the decoder in the reference configuration, reaches the highest interior detail, and its gain over single emission of the same pooled output is resolved.

\subsection{Optional Sketch-Guided Structure Composition}
\label{sec:pilot}
\begin{figure*}[t]
\centering
\includegraphics[width=\textwidth]{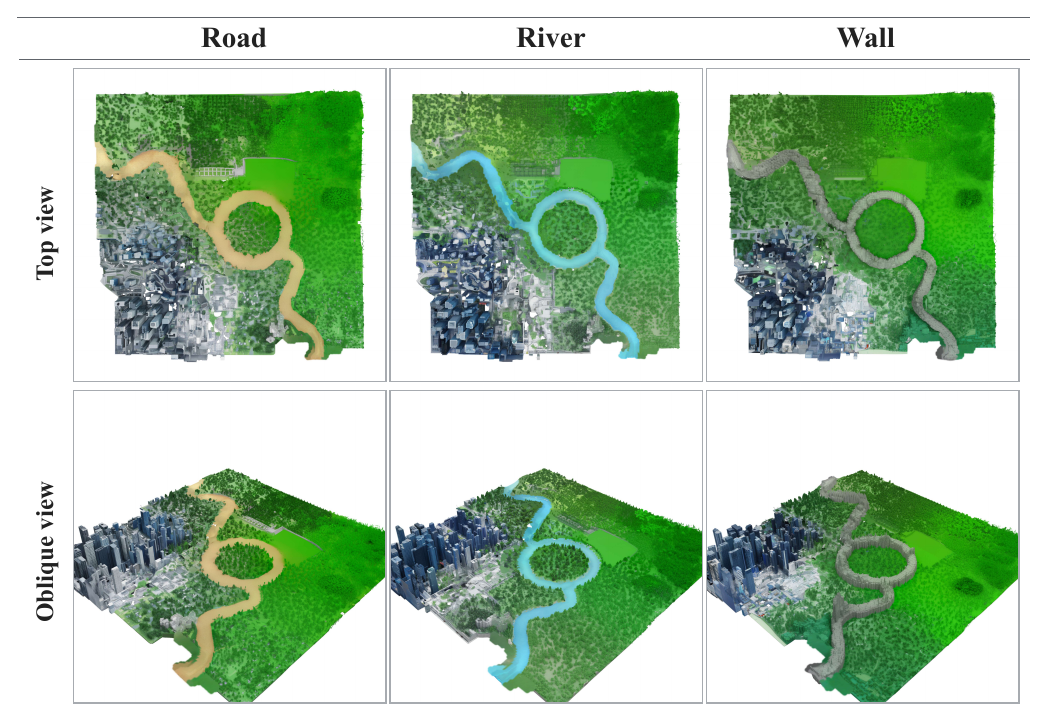}
\caption{\textbf{Sketch-guided road, river, and wall loops.} Top (first row) and oblique (second row) views of the full-module pilots at seed 42, with ring repair and appearance harmonization. Each column places one concept on the same loop guide. The top views compare the resulting paths, and the oblique views show the raised wall against the flatter road and river.}
\label{fig:structure_pilots}
\end{figure*}

Geometric composition, provenance routing, and feature protection are varied to measure changes in the inserted structure and in its agreement with the concept prompt.
Fig.~\ref{fig:structure_pilots} shows full-module road, river, and wall loop pilots at seed 42. Top views compare path layouts, while oblique views distinguish the raised wall from the flatter road and river paths. Ring repair and appearance harmonization are enabled in these pilots. The separate controlled study contains 24 runs: road and river, three seeds, and four conditions on a $5\times5$ world with four corner anchors and a branching/crossing guide. Ring repair, solidification, and harmonization are disabled in that study. Full, No-provenance, and No-feature-protection share composed occupancy within each group; No-geometric-composition uses guide conditioning without composition. The controlled comparison uses road and river. Additional full-module pilots cover loop, parallel-path, and variable-width layouts for road, river, and wall, together with height variation for wall (seed 1201).

Tab.~\ref{tab:structure_results} summarizes the six matched groups in the controlled component study.

\par\addvspace{0.5\baselineskip}
\noindent\begin{minipage}{\columnwidth}
\centering
\scriptsize
\setlength{\tabcolsep}{2.5pt}
\begin{tabular}{@{}lccccc@{}}
\toprule
Variant & AC & Concept CLIP $\uparrow$ & Coverage $\uparrow$ & Gaps $\downarrow$ & Time (s)\\
\midrule
Full & 0.2113 & 0.1647 & 0.9992 & 1.0 & 1746.9\\
No geometric comp. & 0.2114 & 0.1224 & -- & -- & 763.7\\
No provenance & 0.2107 & 0.1633 & 0.9992 & 1.0 & 940.7\\
No feature protection & 0.2117 & 0.1559 & 0.9992 & 1.0 & 589.8\\
\bottomrule
\end{tabular}
\captionof{table}{\textbf{Structure-component ablation.} Means over road and river at three seeds ($n=6$). Coverage and gaps are occupancy diagnostics from provenance-labelled concept voxels; the two columns are blank when geometric composition is removed.}
\label{tab:structure_results}
\end{minipage}\par\addvspace{0.5\baselineskip}

Full paths have mean coverage $0.9992$, endpoint coverage $0.9898$, no false connections, and an average of one one-voxel gap. Relative to Full, removing geometric composition changes concept CLIP by $-0.0423$ (paired 95\% CI $[-0.0592,-0.0254]$), removing feature protection by $-0.0088$ $[-0.0181,-0.0018]$, and removing provenance by $-0.0014$ $[-0.0089,0.0040]$.

\subsection{Computational Cost and Scaling}
\label{sec:cost}
Generation time, sampled GPU memory, and exported model size are reported as the method, anchor count, and window count vary.
For $J$ windows, $K$ anchors, $T$ tokens, feature dimension $d$, and $I$ iterations, dense OT costs $O(JKIT^2d)$, with worst-case assignment $O(JKIT^3)$. Tab.~\ref{tab:cost_results} reports total time, sampled GPU peak, and exported PLY size for 36 case--seed pairs per method in the $5\times5$ benchmark; Grid3 times appear in Tab.~\ref{tab:main_results}.

\par\addvspace{0.5\baselineskip}
\noindent\begin{minipage}{\columnwidth}
\centering
\small
\setlength{\tabcolsep}{4pt}
\begin{tabular}{@{}lcccc@{}}
\toprule
Method & $n$ & Total time (s) & GPU peak (GiB) & PLY (MiB)\\
\midrule
BB & 36 & $422.9\pm99.2$ & 7.61 & 939.9\\
Linear--B & 36 & $365.5\pm76.6$ & 7.22 & 878.3\\
OB (ours) & 36 & $350.6\pm65.9$ & 7.19 & 808.2\\
\bottomrule
\end{tabular}
\captionof{table}{\textbf{Computational cost on the $5\times5$ benchmark.} Times are mean$\pm$standard deviation. GPU peak is the sampled peak.}
\label{tab:cost_results}
\end{minipage}\par\addvspace{0.5\baselineskip}

One fixed OB case takes 321.4~s cold and $320.7\pm1.6$~s over five warm runs, with a 6.95~GiB sampled peak. Structure Full averages 1,746.9~s versus 589.8~s without two-pass feature protection, showing donor/provenance overhead. Completed scans use three seeds per configuration. At $J=9$, mean times for $K=2,3,4$ are 298.4, 299.5, and 276.0~s, while AC is $0.2058$, $0.1941$, and $0.1982$, respectively. At $K=4$, increasing $J$ from 4 to 25 raises mean time from 209.3 to 565.9~s and Gaussian count from 1.67 to 14.72 million, with sampled GPU peaks of 6.24--7.82~GiB across all configurations. AC increases from $0.1963$ to $0.2263$ over this sweep.
Within the present experimental range, the number of windows has a clearer effect on cost than the number of anchors: at $J=9$, mean time stays near 280--300~s for $K=2,3,4$, while raising $J$ from 4 to 25 increases both time and Gaussian count, with sampled GPU peak remaining within 6.24--7.82~GiB. On this $5\times5$ benchmark OB has the lowest mean time and the smallest export; two-pass structure generation accounts for the increase from 589.8 to 1,746.9~s.

\subsection{Grid3 Qualitative Gallery}
Matched top views for the Grid3 cases aggregated in Tab.~\ref{tab:main_results} are collected below.
Within each row, BB, Linear--B, and OB share the anchor layout, prompts, and seed. BB blends both stages, Linear--B interpolates the sparse-structure tokens by index, and OB is the reference configuration.

\begin{figure*}[tp]
\centering
\includegraphics[width=\textwidth,height=0.72\textheight,keepaspectratio]{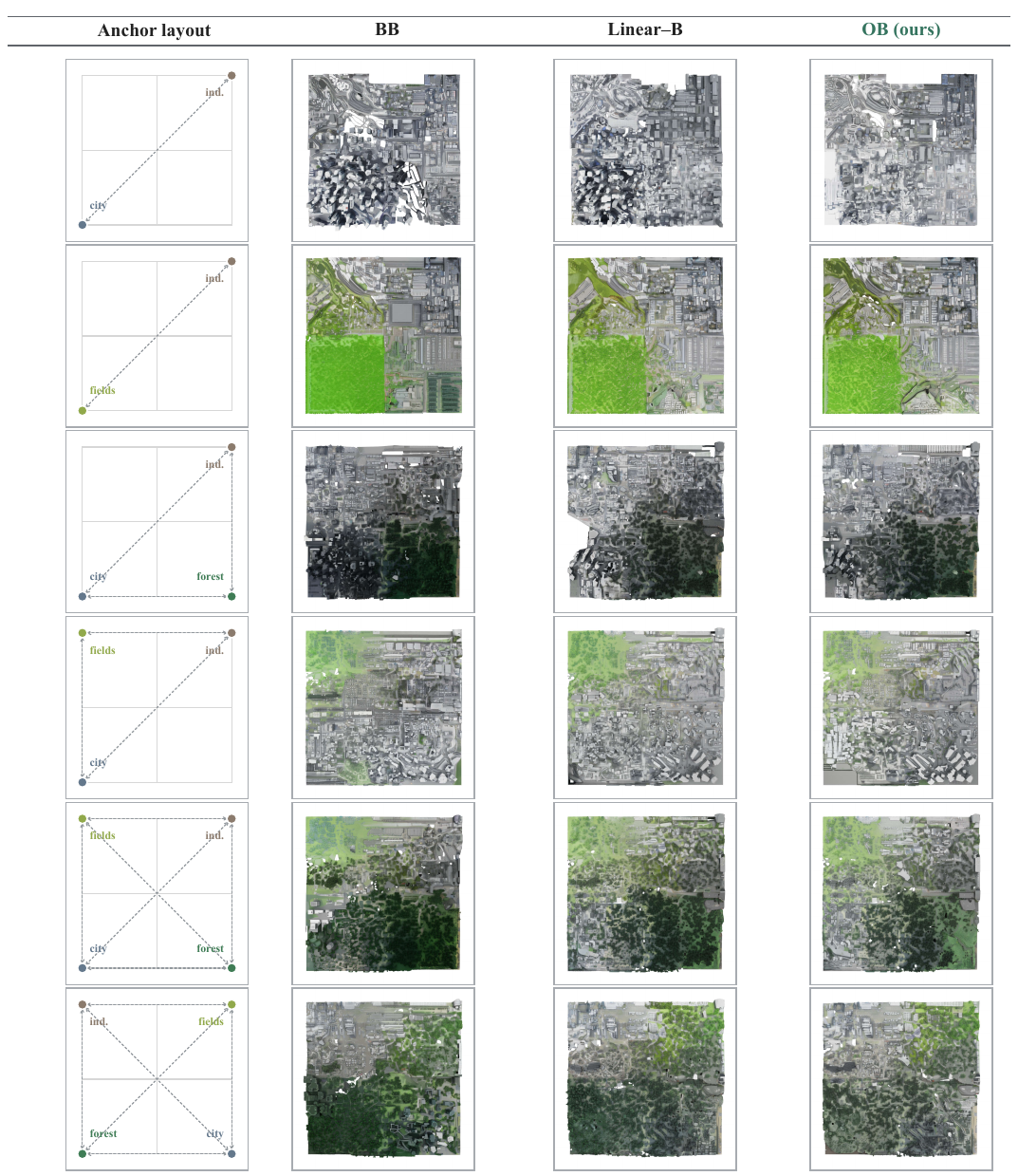}
\caption{\textbf{Grid3 qualitative comparison with anchor layouts.} The first column sketches ground-plane anchor positions and bidirectional links between anchor pairs. Matched top views span two, three, and four anchors. The first two rows use seed 2656; rows 3--6 use seed 3403. Tab.~\ref{tab:main_results} retains all 144 case--seed pairs per method.}
\label{fig:grid3_gallery}
\end{figure*}

\clearpage
\onecolumn
\section{Notation}
Table~\ref{tab:notation} summarizes the symbols and abbreviations used in the main text and appendices. Indices used only as local summation variables inherit their ranges from the corresponding equation.

{\small
\begin{longtable}{@{}p{0.22\linewidth}p{0.72\linewidth}@{}}
\caption{Symbols and abbreviations used in this paper.}
\label{tab:notation}\\
\toprule
\textbf{Symbol} & \textbf{Meaning} \\
\midrule
\endfirsthead
\toprule
\textbf{Symbol} & \textbf{Meaning} \\
\midrule
\endhead

\multicolumn{2}{@{}l}{\textbf{General conventions and spatial inputs}}\\
\midrule
$\R$, $\mathbb Z$ & Real numbers and integers, respectively. \\
$\|\cdot\|_2$, $\|\cdot\|_F$ & Euclidean and Frobenius norms. \\
$K$, $J$ & Numbers of text anchors and local windows. \\
$k$, $j$ & Anchor and window indices; $m$ is another local window index. \\
$i$, $l$ & Token indices in the transport formulation. \\
$\mathbf a_k\in\R^2$, $p_k$ & Ground-plane location and complete text prompt of anchor $k$. \\
$C_k\in\R^{T\times d}$ & Contextual token-condition matrix for anchor $k$. \\
$\mathbf c_{ki}\in\R^d$ & Token $i$ of anchor condition $C_k$. \\
$T$, $d$ & Token count and token-feature dimension; $T=77$, $d=768$. \\
$\mathcal X$ & Set of occupied world-voxel coordinates. \\
$\mathbf x$ & A world position, usually a voxel coordinate. \\
$\Omega_j\subset\mathbb Z^3$ & Voxel-coordinate set covered by window $j$. \\
$\mathbf o_j\in\R^3$ & Center of window $j$. \\
$R_j$ & Restriction to window $j$, including translation into its local frame. \\
$\pi:\R^3\to\R^2$ & Projection onto ground-plane coordinates. \\
$\mathrm S$, $\mathrm L$ & Sparse-structure (SS) and structured-latent (SLAT) stages. \\
$s\in\{\mathrm S,\mathrm L\}$ & Stage index. \\
$w_{jk}^{(s)}$ & Influence of anchor $k$ on window $j$ at stage $s$. \\
$\sigma_s$ & Spatial anchor-influence bandwidth at stage $s$. \\
$\sigma$ & Shared anchor-influence bandwidth when a single value is used in an experiment. \\
\midrule

\multicolumn{2}{@{}l}{\textbf{Token measures and optimal transport}}\\
\midrule
$C$, $\mathbf c_i$ & A generic condition matrix and its $i$th token feature. \\
$\mu_C$ & Empirical token measure associated with condition $C$. \\
$\mu_k$, $\nu_j$ & Empirical measures of anchor $k$ and fused window condition $j$. \\
$\delta_{\mathbf c}$ & Dirac unit mass located at feature $\mathbf c$. \\
$\mathbf z_{ji}$ & The $i$th support vector of the fused condition for window $j$. \\
$Z_j\in\R^{T\times d}$ & Fused support matrix for window $j$. \\
$\mathbf q\in\R^{d_h}$ & Projected 3D latent query for one attention head. \\
$d_h$ & Attention-head dimension. \\
$W_K$, $W_V$ & Key and value projection matrices. \\
$\kappa_{\mathbf q}(\mathbf c)$ & Unnormalized exponential attention score between $\mathbf q$ and $\mathbf c$. \\
$\mathrm{Attn}(\mathbf q;C)$ & Cross-attention output for query $\mathbf q$ under condition $C$. \\
$\mathbb E_{\mathbf c\sim\mu_C}$ & Expectation over tokens drawn from $\mu_C$. \\
$Z_j^{\mathrm{lin}}$ & Indexwise linearly interpolated condition for window $j$. \\
$Z_j^*$ & A minimizing barycenter support; $*$ marks an optimized quantity. \\
$W_2^2(\nu,\mu)$ & Squared 2-Wasserstein distance between measures $\nu$ and $\mu$. \\
$P$, $P_{il}$ & Transport plan and its mass from support token $i$ to anchor token $l$. \\
$\mathcal U_T$ & Set of $T\times T$ transport plans with uniform row and column masses. \\
$\mathbf 1$ & All-ones vector used in the transport-margin constraints. \\
$w$ & Weight of the second anchor in the two-anchor solution. \\
$\sigma^*$ & Optimal one-to-one assignment between two anchor token sets. \\
$\mathbf z_i^*$ & The $i$th support vector of the two-anchor global minimizer. \\
$r$ & Alternating OT iteration index. \\
$Z_j^{(r)}$ & Candidate fused support at OT iteration $r$. \\
$P_{jk}^{(r)}$ & Transport plan between $Z_j^{(r)}$ and anchor condition $C_k$. \\
$I$ & OT iteration count in the computational-cost model. \\
$\Delta Z$ & Relative condition difference between OT and indexwise interpolation. \\
Non-ID & Fraction of non-identity transport assignments. \\
Neighbor diff. & Support-aligned change between assignments in neighboring windows. \\
\midrule

\multicolumn{2}{@{}l}{\textbf{Shared-world generation}}\\
\midrule
$\mathbf h(\mathbf x)$ & SLAT feature at occupied coordinate $\mathbf x$. \\
$v_\theta^{(\mathrm S)}$, $v_\theta^{(\mathrm L)}$ & Frozen SS and SLAT flow models with parameters $\theta$. \\
$\mathbf z_t$, $\mathbf h_t$ & Noisy SS and SLAT world states at time $t$. \\
$\mathbf u_j^{(\mathrm S)}(t)$, $\mathbf u_j^{(\mathrm L)}(t)$ & Conditional velocity predictions for window $j$. \\
$t$, $t_n$ & Continuous sampling time and the $n$th integration time. \\
$G_j$ & Local Gaussian overlap kernel for window $j$. \\
$b_j(\mathbf x)$ & Normalized overlap weight of window $j$ at $\mathbf x$. \\
$\ind[\mathbf x\in\Omega_j]$ & Indicator that position $\mathbf x$ is covered by window $j$. \\
$\widehat{\mathbf v}_j$ & Guided local velocity prediction for window $j$. \\
$\overline{\mathbf v}_t$ & Overlap-pooled world velocity at time $t$. \\
$\mathbf s_t$ & Shared state of the current generation stage. \\
$\gamma$ & Classifier-free guidance strength. \\
$\zeta$ & TRELLIS time-rescaling parameter; $\zeta=3$ in the reference setup. \\
\midrule

\multicolumn{2}{@{}l}{\textbf{Sketch-guided structure composition}}\\
\midrule
$c$ & Concept index. \\
$q_c(\mathbf x)$ & Routed influence of concept $c$ at $\mathbf x$, including its transition shell. \\
$\rho(\mathbf x)$ & Total concept influence, $\min(1,\sum_c q_c(\mathbf x))$. \\
$\mathbf u(\mathbf x)$ & Provenance-routed conditional velocity at $\mathbf x$. \\
$\mathbf u_E$, $\mathbf u_c$ & Environment-conditioned and concept-$c$-conditioned velocities. \\
Coverage, gaps & Occupancy diagnostics for provenance-labelled concept paths; they are not rendered-quality scores. \\
\midrule

\multicolumn{2}{@{}l}{\textbf{Gaussian decoding}}\\
\midrule
$\boldsymbol\ell_j(\mathbf x)$ & Raw Gaussian-decoder output for voxel $\mathbf x$ in window $j$. \\
$\overline{\boldsymbol\ell}(\mathbf x)$ & Pooled raw decoder output at $\mathbf x$. \\
$d_j(\mathbf x)$ & Gaussian decoder-pooling weight for window $j$ at $\mathbf x$. \\
$\sigma_D$ & Spatial bandwidth for decoder pooling; $\sigma_D=16$ voxels in the reference setup. \\
$\mathbf p$ & Gaussian center in world coordinates. \\
$\eta_j(\mathbf p)$ & Normalized soft-Voronoi weight of window $j$ at $\mathbf p$. \\
$\alpha$ & Original or target Gaussian opacity. \\
$\alpha_j$ & Opacity assigned to the copy emitted by window $j$. \\
Boundary & Mean RGB jump at window boundaries; lower is better. \\
Detail & Interior Laplacian energy used as a detail diagnostic. \\
\midrule

\multicolumn{2}{@{}l}{\textbf{Experimental configurations}}\\
\midrule
BB & Prediction blending in both SS and SLAT. \\
Linear--B & SS indexwise token interpolation with SLAT prediction blending. \\
OB & Reference configuration: SS token OT, SLAT prediction blending, and pooled overlapping Gaussian emission with coverage-preserving opacity. \\
BO & SS prediction blending with SLAT token OT. \\
OO & Token OT in both SS and SLAT. \\
A & Independent decoder outputs with hard-Voronoi single emission. \\
B & Independent overlapping decoder emission with linear opacity weights. \\
C & Independent overlapping decoder emission with coverage-preserving opacity. \\
D & Pooled decoder outputs with single emission. \\
E & Pooled overlapping decoder emission with coverage-preserving opacity; the reference OB decoder. \\
\midrule

\multicolumn{2}{@{}l}{\textbf{Evaluation metrics and statistics}}\\
\midrule
AC & Mean CLIP ViT-L/14 cosine similarity between each anchor-centered regional render and its own complete prompt, averaged over anchors and case--seed pairs. \\
RS & Regional semantic specificity: softmax-normalized diagonal similarity over all anchor prompts, with temperature $\tau$. It measures semantic separability, not global layout. \\
Tile AC, Tile RS & AC and RS computed at every tile center using the nearest anchor's prompt, then averaged over all nine Grid3 tiles. \\
$\Delta$AC, $\Delta$RS & Mean absolute adjacent-tile changes in the tile-by-prompt similarity and specificity matrices; spatial diagnostics, not higher-is-better metrics. \\
$s_{ij}$ & CLIP similarity between regional render $i$ and anchor prompt $j$ in the evaluation equations. \\
$\tau$ & Regional-specificity softmax temperature; $\tau=0.01$. \\
CI & Confidence interval; paired 95\% percentile-bootstrap intervals are used for method differences. \\
$n$ & Number of evaluated runs, cases, or matched groups, as specified by each table. \\
$O(\cdot)$ & Asymptotic computational complexity. \\
\bottomrule
\end{longtable}
}

\end{document}